\documentclass[letterpaper]{article}
\usepackage{aaai2027}
\usepackage[hyphens]{url}
\usepackage{graphicx}
\usepackage{natbib}
\usepackage{caption}
\usepackage{amsmath}
\usepackage{amsfonts}
\usepackage{amssymb}
\usepackage{array}
\usepackage{booktabs}
\usepackage{multirow}
\usepackage[table]{xcolor}

\title{ParkFlow: Stabilization-Aware Flow Matching for End-to-End Autonomous Parking}
\author{
    Sai Li\equalcontrib\textsuperscript{\rm 1,2},
    Rui Yu\equalcontrib\textsuperscript{\rm 1,2},
    Wenhao Yu\textsuperscript{\rm 1},
    Guanting Ye\textsuperscript{\rm 3},\\
    Junrui Zhang\textsuperscript{\rm 1},
    Mingkai LI\textsuperscript{\rm 4},
    Jianmin Ji\corresponding\textsuperscript{\rm 1,2}
}
\affiliations{
    \textsuperscript{\rm 1}University of Science and Technology of China\\
    \textsuperscript{\rm 2}Institute of Artificial Intelligence, Hefei Comprehensive National Science Center\\
    \textsuperscript{\rm 3}University of Macau\\
    \textsuperscript{\rm 4}Hong Kong Polytechnic University\\
    \{li\_sai, yrui96804, wenhaoyu, zhangjunrui\}@mail.ustc.edu.cn,\\
    yc47983@um.edu.mo, mingkai.li@polyu.edu.hk, jianmin@ustc.edu.cn
}

\begin{document}
\maketitle

\begin{abstract}
Autonomous parking requires precise, temporally stable, goal-consistent, and efficient closed-loop control under tight geometric constraints. Existing end-to-end parking policies are commonly trained using deterministic regression, while generative policies provide an alternative for modeling conditional control distributions. Parking demonstrations may contain heterogeneous corrective behaviors, for which point-estimation policies can produce averaged or inconsistent controls. Rectified Flow provides an ODE-based approach to conditional control generation, but applying a naive flow-based policy in a receding-horizon loop can produce high-frequency variations in continuous controls and unstable gear transitions. We propose \textbf{ParkFlow}, a stabilization-aware framework that instantiates conditional control generation using Rectified Flow and jointly regularizes temporal variations in continuous actions and transitions in discrete gear predictions. In closed-loop CARLA experiments, ParkFlow achieves a Target Success Rate of 96.88\%, a Collision Rate of 0.35\% and an inference time of 0.093\,s per planning call. Among the evaluated methods, these results indicate a favorable closed-loop success--safety trade-off while maintaining competitive accuracy and inference efficiency.
\end{abstract}

\begin{figure}[ht]
  \centering
  \includegraphics[width=\linewidth]{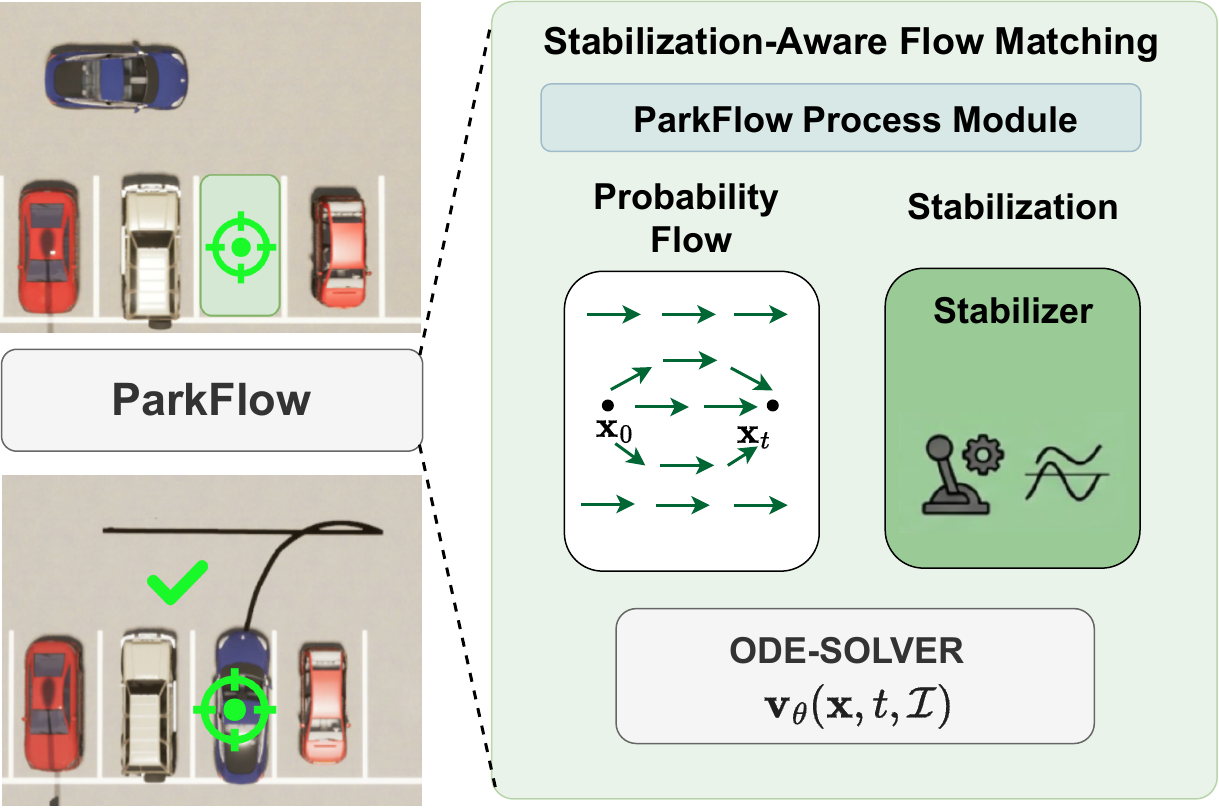}
  \caption{\textbf{ParkFlow} combines conditional Rectified Flow generation with jointly trained continuous-action smoothness and gear-transition consistency objectives. Fixed-step ODE integration produces receding-horizon controls.}
  \label{fig:teaser}
\end{figure}
\section{Introduction}

Autonomous parking requires precise low-speed maneuvers in highly constrained environments such as narrow corridors and cluttered parking lots. Conventional automatic parking systems typically adopt a modular pipeline consisting of perception, localization, planning, and control modules~\cite{khalid2021smart}.Although such modular pipelines provide interpretability and engineering flexibility, errors and interface mismatches between modules can accumulate and degrade closed-loop performance in cluttered parking environments.

End-to-end (E2E) learning offers an alternative by directly mapping surround-view observations, ego states, and a target parking goal to control commands within a unified model. Existing E2E parking methods are commonly trained with deterministic regression objectives because they are simple and computationally efficient. However, parking demonstrations may contain heterogeneous corrective behaviors: similar observations can be associated with different steering, acceleration, or gear decisions because of local geometry, goal alignment, and demonstration-specific corrections. A point-estimation policy may average these behaviors and produce weak or inconsistent actions. More importantly, regardless of whether multiple feasible solutions exist, a practical parking policy must generate commands that remain precise, temporally stable, goal-consistent, and sufficiently fast for closed-loop execution.

Generative control models provide a flexible way to model conditional action distributions rather than a single point estimate. Diffusion-based policies have demonstrated strong distribution-modeling capability, but their sampling procedure relies on iterative denoising steps and therefore introduces a performance--latency trade-off in real-time control~\cite{ho2020denoising}. Flow Matching (FM) provides an ODE-based alternative by learning a time-dependent vector field that transports a simple prior distribution toward the expert control distribution.~\cite{lipman2022flow} In this work, ParkFlow adopts the Rectified Flow formulation~\cite{liu2022rectifiedflow}, which uses straight probability paths between Gaussian noise and expert controls and enables fixed-step numerical integration during inference.

\textbf{Closed-loop stability challenge.}
Our experiments show that a vanilla Flow Matching policy can exhibit stability issues in parking control. The generated actions may contain high-frequency variations in continuous controls. These artifacts can emerge during closed-loop execution and degrade reliability in narrow parking environments.
Actions can be adjusted at execution time, through filtering or gear hysteresis in parking. ParkFlow instead studies whether temporal regularity can be incorporated into the policy objective itself; our experiments evaluate this training-time design through objective ablations rather than a direct comparison with tuned post-hoc filters.

To address this issue, we propose \textbf{ParkFlow}, a \textbf{stabilization-aware Flow Matching} framework for end-to-end autonomous parking. The key idea is to incorporate stabilization-oriented learning objectives directly into FM training, encouraging smooth continuous actions and temporally consistent gear predictions. This formulation jointly optimizes action generation and temporal regularity within a unified training objective.
We validate ParkFlow through closed-loop experiments in the CARLA simulator. ParkFlow achieves the highest TSR and a low collision rate among the evaluated methods, demonstrating a favorable closed-loop success--safety trade-off while maintaining competitive accuracy and inference efficiency.
The main contributions of this work are summarized as follows:

\begin{itemize}

\item We introduce ParkFlow, a conditional Rectified Flow policy that generates multi-step continuous controls and jointly predicts discrete gear commands for end-to-end autonomous parking, while retaining efficient fixed-step ODE inference.

\item We propose a stabilization-aware training objective that couples first- and second-order temporal smoothness regularization for continuous actions with transition-consistency regularization for discrete gear predictions.  

\item We provide closed-loop evaluation against representative parking baselines, together with objective ablations, continuous-control variation, gear-switching behavior, and integration-step analysis. The results show that the two stabilization objectives are complementary and improve the overall success--safety--efficiency balance of the evaluated flow-based policy.

\end{itemize}

 \begin{figure*}[t] 
    \centering
    \includegraphics[width=\textwidth]{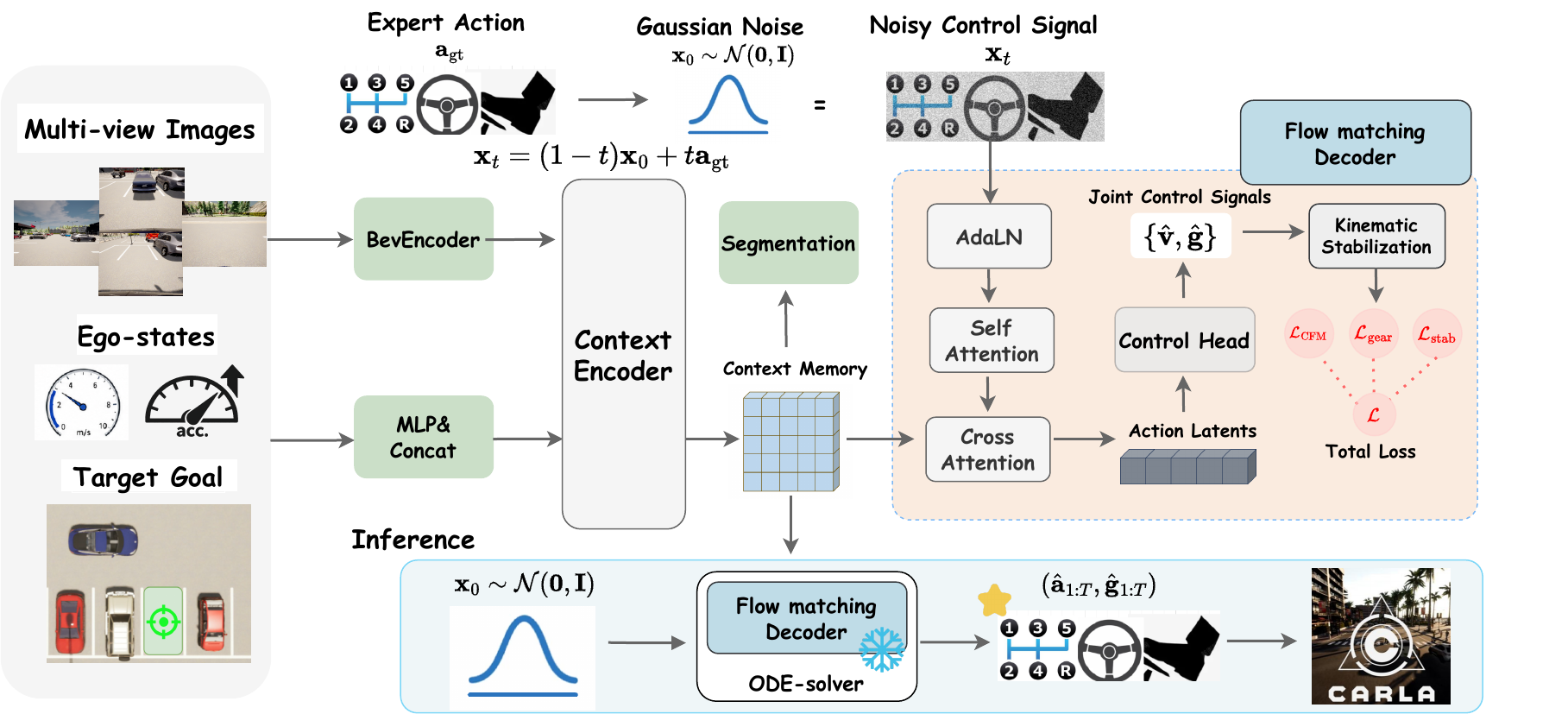}
    \caption{
    Overview of \textbf{ParkFlow}, a stabilization-aware flow matching framework for end-to-end autonomous parking.
    Multi-view images, ego states, and the target parking goal are encoded into a BEV scene representation, and a Transformer-based flow matching decoder predicts the velocity field to generate control signals.
    Stabilization objectives regularize control dynamics, while an ODE solver integrates the learned vector field during inference for efficient closed-loop parking in CARLA.
    }
    \label{fig:pipeline}
\end{figure*}

\section{Related Work}

\subsection{BEV Representations for Autonomous Driving}

Bird’s-Eye-View (BEV) has become a widely adopted spatial representation in autonomous driving for tasks such as semantic segmentation, object detection, and end-to-end planning. Compared with perspective views, BEV provides a vehicle-centric top-down coordinate system with explicit physical interpretability, alleviating scale ambiguity caused by perspective distortion and facilitating multimodal sensor fusion.
A key challenge in BEV perception is lifting 2D image features into 3D space. Existing approaches can be broadly categorized into geometry-based and Transformer-based methods. Geometry-based methods rely on depth estimation to project image features into 3D space. LSS~\cite{philion2020lift} introduced the Lift-Splat-Shoot paradigm by predicting depth distributions and projecting frustum features onto the BEV plane. Subsequent works such as BEVDepth~\cite{li2023bevdepth}, BEVDet~\cite{huang2021bevdet}, and FastBEV~\cite{li2024fast} further improved depth supervision and computational efficiency.

Transformer-based approaches instead learn the 2D-to-3D mapping implicitly using attention mechanisms within a unified architecture. Methods such as DETR3D~\cite{wang2022detr3d}, PETR~\cite{liu2022petr}, and BEVFormer~\cite{li2024bevformer} employ query-based attention to effectively aggregate multi-view image information into a unified BEV space. In addition, frameworks like TransFuser~\cite{chitta2022transfuser} and ST-P3~\cite{hu2022st} further leverage BEV representations to support unified perception and planning within end-to-end autonomous driving systems.

\subsection{End-to-End Autonomous Parking}

End-to-end autonomous driving directly maps sensor observations to control commands, avoiding error accumulation in modular pipelines. Road-driving planners address diverse traffic scenarios~\cite{hu2023planning,jiang2023vad,zhang2025cafead}, while parking requires precise low-speed maneuvers in unstructured surroundings.
Early learning-based parking methods focused on slot detection and trajectory prediction. ParkPredict~\cite{shen2020parkpredict} introduced a CNN-LSTM model for parking-slot and waypoint prediction, later extended by ParkPredict+~\cite{shen2022parkpredict+} using Transformer architectures for future trajectory generation. More recent works adopt full end-to-end frameworks. For example, E2E-Parking~\cite{yang2024e2e} directly maps multi-view camera inputs to control signals in the CARLA simulator, while E2E-Dataset~\cite{gao2025e2e} provides a large-scale benchmark dataset for reproducible evaluation. Parking policies use goal conditioning or trajectory decoding~\cite{li2024parkinge2e,du2025transparking,fu2025parkformer}, including joint prediction of trajectories and forward/reverse motion states~\cite{miao2026sunnyparking}.

\subsection{Flow Matching in Trajectory Generation}

Diffusion models have recently gained popularity due to their stable training and strong capability in modeling multimodal distributions. Methods such as DDPM~\cite{ho2020denoising} and DDIM~\cite{song2020denoising} were originally proposed for image synthesis and later extended to trajectory generation. For instance, Diffusion Policy~\cite{chi2025diffusion} employs diffusion processes for conditional action generation, mitigating the averaging effect of deterministic regression models.

Iterative denoising can slow action generation~\cite{geng2026trajwam}. Flow Matching (FM)~\cite{lipman2022flow} has recently emerged as an efficient alternative that learns deterministic probability flows for fast sampling. Recent works such as TrajFlow~\cite{yan2025trajflow} and GoalFlow~\cite{xing2025goalflow} explore FM for trajectory generation and constraint-aware planning. FlowPolicy~\cite{zhang2025flowpolicy} and Riemannian FM Policy~\cite{braun2024rfmp} address inference efficiency and geometric structure, respectively, while CoLA-Flow~\cite{wu2026colaflow}, Streaming Flow Policy~\cite{jiang2025streamingflow}, and trajectory-consistent FM~\cite{ahmed2026trajectoryconsistent} improve action coherence through latent trajectories, streaming generation, and integrated trajectory supervision, respectively. In contrast, ParkFlow regularizes continuous controls and gear probabilities directly during training for closed-loop parking.

\section{Method}

\subsection{Problem Formulation}\label{sec:problem_formulation}

We formulate end-to-end autonomous parking as a conditional generative sequence modeling problem.
Let $\mathcal{D}=\{(\mathcal{X}^{(i)}, \mathcal{C}^{(i)})\}_{i=1}^{N}$ denote an expert dataset,
where $\mathcal{X}$ represents multimodal observations (e.g., surround-view images, ego states, and goals), and $\mathcal{C}$ denotes the corresponding control sequence.
Specifically, we define $\mathcal{C}=(\mathbf{a}_{1:T},\mathbf{g}_{1:T})$,
where $\mathbf{a}_t \in \mathbb{R}^{2}$ denotes continuous control signals
(signed acceleration and steering), and $\mathbf{g}_t \in \{0,1\}$ denotes the discrete gear state.
Following common practice in end-to-end driving models, throttle and brake are represented using a single signed acceleration variable,
where positive and negative values indicate throttle and braking, respectively.

Our objective is to learn the conditional distribution
\begin{equation}
p(\mathcal{C}\mid \mathcal{X})
=
p(\mathbf{a}_{1:T},\mathbf{g}_{1:T}\mid \mathcal{X}),
\label{eq:goal_dist}
\end{equation}
which models the joint generation of continuous actions and discrete gear states.

We model the conditional continuous-control distribution using the Rectified Flow formulation introduced in Sec.~\ref{sec:rectified_flow}. In parallel, the discrete gear sequence is predicted by a classification head. The corresponding training losses and stabilization regularizers are summarized in Sec.~\ref{sec:stabilization}.

\subsection{Overview of Architecture}

As illustrated in Fig.~\ref{fig:pipeline}, ParkFlow encodes multi-view RGB
images into a BEV representation, fuses it with ego-motion and target-goal
information, and conditions a Flow Matching decoder that predicts continuous
control velocities and discrete gear logits.

\subsection{Perception Module}

Given a surround-view camera system, each input image is defined as 
$\mathbf{I} \in \mathbb{R}^{3 \times H \times W}$.
Each camera view (indexed by $c \in \{1,\dots,N_c\}$) is processed by a shared 2D backbone to extract image features
$\mathbf{F}^{(c)} \in \mathbb{R}^{C_f \times H_f \times W_f}$,
where $C_f$ denotes the feature dimension and $H_f, W_f$ denote the downsampled spatial resolution.
Following the LSS paradigm~\cite{philion2020lift}, we predict a per-pixel depth distribution and lift image features into 3D space by distributing features along discretized depth bins. Using known camera intrinsics and extrinsics, the lifted features are projected into a unified BEV coordinate frame. Features from all camera views are accumulated onto a discretized BEV grid, producing the BEV representation
$\mathbf{F}_{\mathrm{bev}} \in \mathbb{R}^{C_b \times H_b \times W_b}$.
We apply an auxiliary depth supervision loss during training,
$\mathcal{L}_{\mathrm{depth}} = \mathrm{BCE}(\hat{\mathbf{D}}, \mathbf{D}^{*})$,
which provides geometric regularization for BEV learning and is discarded during inference.

\subsection{Context Fusion Encoder}
\label{sec:encoder}

The BEV representation $\mathbf{F}_{\mathrm{bev}}$ encodes dense spatial scene geometry. However, directly operating on high-resolution grids is computationally inefficient for sequence modeling. We therefore transform it into a compact token-based memory representation.

\subsubsection{BEV Tokenization and Condition Embedding}
We project $\mathbf{F}_{\mathrm{bev}}$ into a fixed-length spatial token sequence $\mathbf{M}_0 \in \mathbb{R}^{N_m \times d}$, where $N_m$ denotes the number of spatial tokens and $d$ represents the embedding dimension.
To incorporate planning context, ego-motion features $\mathbf{e} \in \mathbb{R}^{3}$ and target parking goal coordinates $\mathbf{p} \in \mathbb{R}^{3}$ are projected into a shared continuous space~\cite{yip2026sope,ye2026c2rope}. This forms condition query vectors $\mathbf{q}_e, \mathbf{q}_p \in \mathbb{R}^{d}$, which are concatenated to construct the condition query set $\mathbf{Q} = [\mathbf{q}_e; \mathbf{q}_p] \in \mathbb{R}^{2 \times d}$.

\begin{figure*}[t]
    \centering
    \includegraphics[width=\textwidth]{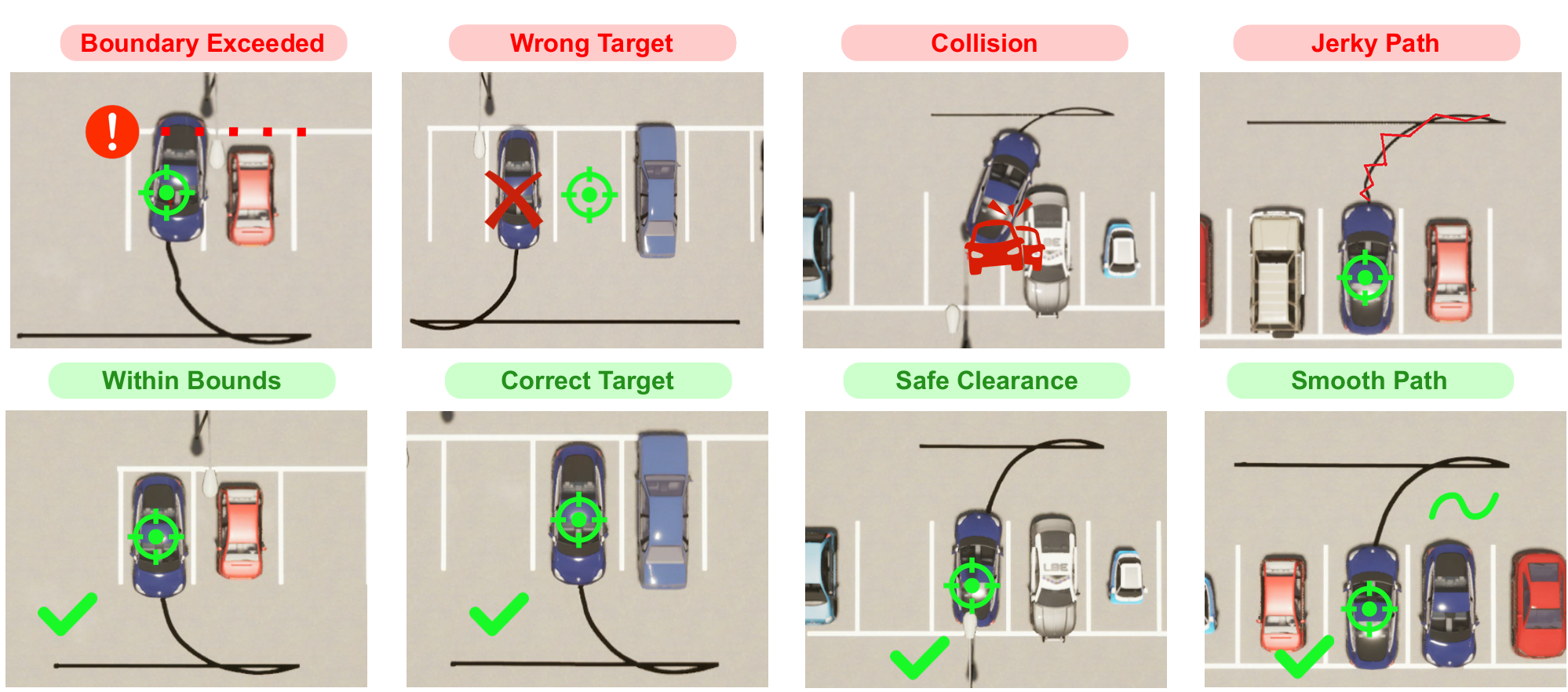}
    \caption{The top row (red) illustrates representative parking failures, including boundary violations, collisions, and jerky paths. The bottom row (green) shows representative ParkFlow rollouts that remain within the parking boundaries and approach the designated target smoothly. Green icons mark the designated target.}
    \label{fig:compare}
\end{figure*}

\subsubsection{Context Encoding and Auxiliary Segmentation}
The tokenized BEV memory $\mathbf{M}_0$ is processed by a Transformer encoder. Self-attention captures spatial interactions among BEV tokens, while cross-attention allows the condition queries $\mathbf{Q}$ to attend to $\mathbf{M}_0$, thereby injecting planning conditions. The resulting context-aware memory $\mathbf{M}_{\mathrm{enc}} \in \mathbb{R}^{N_m \times d}$ serves as the key-value source for the subsequent control decoder.
To explicitly encourage spatial awareness in the encoded representation, we introduce an auxiliary BEV segmentation head $\psi_{\mathrm{seg}}$ that predicts segmentation logits $\hat{\mathbf{S}} = \psi_{\mathrm{seg}}(\mathrm{Reshape}(\mathbf{M}_{\mathrm{enc}}))$. This branch is supervised by an auxiliary segmentation loss, included in the overall objective in Sec.~\ref{sec:stabilization}, and is discarded during inference to maintain efficiency.

\subsection{Flow-based Control Decoder}
\label{sec:decoder}

Given the context-aware memory $\mathbf{M}_{\mathrm{enc}}$, the decoder generates future controls via conditional flow modeling and a parallel discrete classification head.

\subsubsection{Rectified Flow for Control Generation}
\label{sec:rectified_flow}

We instantiate conditional flow matching using the straight probability path adopted in Rectified Flow~\cite{liu2022rectifiedflow}. The expert continuous-control sequence is vectorized as $\mathbf{a}=\mathrm{vec}(\mathbf{a}_{1:T})\in\mathbb{R}^{2T}$. During training, we sample a prior $\mathbf{x}_0\sim\mathcal{N}(\mathbf{0},\mathbf{I})$ and a flow time $\tau\sim\mathcal{U}[0,1]$. The straight interpolation from the prior to the expert action is
\begin{equation}
\mathbf{x}_{\tau}=(1-\tau)\mathbf{x}_0+\tau\mathbf{a}.
\label{eq:rf_path}
\end{equation}
Its target velocity is constant along the path:
\begin{equation}
\mathbf{u}_{\tau}(\mathbf{x}_0,\mathbf{a})
=\frac{\mathrm{d}\mathbf{x}_{\tau}}{\mathrm{d}\tau}
=\mathbf{a}-\mathbf{x}_0.
\label{eq:rf_velocity}
\end{equation}
Conditioned on the encoded observations and parking goal through $\mathbf{M}_{\mathrm{enc}}$, the decoder predicts $\hat{\mathbf{v}}_{\tau}=\mathbf{v}_{\theta}(\mathbf{x}_{\tau},\tau,\mathbf{M}_{\mathrm{enc}})$. Following the implementation, the velocity residual is optimized using an element-wise Smooth L1 penalty with $\beta=1$:
\begin{equation}
\ell_{\beta}(e)=
\begin{cases}
\dfrac{e^2}{2\beta}, & |e|<\beta,\\[3pt]
|e|-\dfrac{\beta}{2}, & \text{otherwise},
\end{cases}
\label{eq:smooth_l1}
\end{equation}
\begin{equation}
\mathcal{L}_{\mathrm{RF}}
=
\mathbb{E}
\left[
\frac{1}{2T}
\sum_{j=1}^{T}\sum_{d=1}^{2}
\ell_{1}\!\left(\hat v_{\tau,j,d}-u_{\tau,j,d}\right)
\right].
\label{eq:rf_objective}
\end{equation}
The expectation is approximated by the mean over the training batch, prediction horizon, and two continuous-action dimensions.

\subsubsection{DiT-style Conditional Decoder}
The interpolated state $\mathbf{x}_{\tau} \in \mathbb{R}^{2T}$ is reshaped into $T$ action tokens, projected to a $d$-dimensional embedding, and augmented with time embeddings.
A Transformer decoder is employed, where cross-attention queries attend to $\mathbf{M}_{\mathrm{enc}}$.
Inspired by the conditioning design in DiT~\cite{peebles2023scalable}, goal information is injected through AdaLN-Zero modulation in self-attention blocks.
Let $\mathbf{h} \in \mathbb{R}^{d}$ denote a token hidden state and $\mathbf{q}_p \in \mathbb{R}^{d}$ the embedded parking-goal condition.
Modulation parameters are produced by an MLP and applied as:
\begin{equation}
\mathrm{AdaLN}(\mathbf{h}; \mathbf{q}_p) = \gamma(\mathbf{q}_p)\odot \mathrm{LN}(\mathbf{h}) + \beta(\mathbf{q}_p),
\label{eq:adaln}
\end{equation}
where $\odot$ denotes element-wise multiplication, and parameters are zero-initialized for stable training.

For a sampled flow state $(\mathbf{x}_{\tau},\tau)$, the decoder outputs hidden states $\mathbf{H}_{\tau}\in\mathbb{R}^{T\times d}$. Two projection heads jointly produce the transport velocity and per-horizon gear logits:
\begin{equation}
\hat{\mathbf{v}}_{\tau}=\rho_v(\mathbf{H}_{\tau})\in\mathbb{R}^{T\times 2},\qquad
\hat{\mathbf{g}}_{\tau}=\rho_g(\mathbf{H}_{\tau})\in\mathbb{R}^{T\times 2}.
\label{eq:decoder_heads}
\end{equation}
Thus, the flow, gear-classification, and gear-transition losses are computed from the same decoder forward pass during training.

\subsubsection{ODE-based Inference}
Inference starts from $\mathbf{x}_0\sim\mathcal{N}(\mathbf{0},\mathbf{I})$ and solves $\mathrm{d}\mathbf{x}/\mathrm{d}\tau=\mathbf{v}_{\theta}(\mathbf{x},\tau,\mathbf{M}_{\mathrm{enc}})$. With $K$ fixed Euler steps and $\Delta\tau=1/K$, the implementation evaluates the network at midpoint time stamps:
\begin{equation}
\tau_k=\frac{k+\tfrac{1}{2}}{K},\qquad
(\hat{\mathbf{v}}_k,\hat{\mathbf{g}}_k)
=f_{\theta}(\mathbf{x}_k,\tau_k,\mathbf{M}_{\mathrm{enc}}),
\label{eq:euler_forward}
\end{equation}
\begin{equation}
\mathbf{x}_{k+1}=\mathbf{x}_k+\Delta\tau\,\mathrm{vec}(\hat{\mathbf{v}}_k),
\qquad k=0,\ldots,K-1.
\label{eq:euler}
\end{equation}
The continuous action sequence is recovered as $\hat{\mathbf{a}}_{1:T}=\mathrm{reshape}(\mathbf{x}_{K})$. The discrete gear sequence is decoded from the logits produced by the final network evaluation,
\begin{equation}
\hat g_j=\arg\max_{c\in\{0,1\}}[\hat{\mathbf{g}}_{K-1}]_{j,c},
\qquad j=1,\ldots,T.
\label{eq:gear_inference}
\end{equation}
No additional decoder call is performed at $\mathbf{x}_K$; therefore, $K$ integration steps require exactly $K$ network function evaluations.

\subsection{Training Objective and Stabilization Regularization}
\label{sec:stabilization}

Closed-loop parking is sensitive to high-frequency continuous-control variations and unstable discrete switching, especially near terminal alignment. ParkFlow therefore augments the base flow and gear objectives with continuous-action smoothness and gear-transition consistency. All terms are evaluated with a single decoder forward pass at the sampled flow time; the ODE solver is not unrolled during training.

\textbf{Training-time terminal-action estimate.}
The vector-field output is not itself an action sequence. To obtain a differentiable estimate of the clean terminal controls, we extrapolate the sampled state to the endpoint of the straight Rectified Flow path:
\begin{equation}
\tilde{\mathbf{x}}_{1}
=
\mathbf{x}_{\tau}+(1-\tau)\,\mathrm{vec}(\hat{\mathbf{v}}_{\tau}),
\qquad
\tilde{\mathbf{a}}_{1:T}=\mathrm{reshape}(\tilde{\mathbf{x}}_{1}).
\label{eq:terminal_action_estimate}
\end{equation}
For the ideal target field, $\mathbf{x}_{\tau}+(1-\tau)\mathbf{u}_{\tau}=\mathbf{a}$; hence Eq.~\eqref{eq:terminal_action_estimate} provides a single-forward-pass estimate of the expert-action endpoint without differentiating through numerical integration.

\textbf{Gear classification.}
Let $g_j\in\{0,1\}$ denote the expert gear label at prediction step $j$. The parallel gear head is supervised by mean cross-entropy:
\begin{equation}
\mathcal{L}_{\mathrm{gear}}
=
\mathbb{E}
\left[
\frac{1}{T}\sum_{j=1}^{T}
\mathrm{CE}(\hat{\mathbf{g}}_{\tau,j},g_j)
\right].
\label{eq:gear_loss}
\end{equation}

\textbf{Continuous-action smoothness.}
We regularize the terminal-action estimate rather than the raw velocity field. Let $\Delta\tilde{\mathbf{a}}_j=\tilde{\mathbf{a}}_j-\tilde{\mathbf{a}}_{j-1}$ and $\Delta^2\tilde{\mathbf{a}}_j=\Delta\tilde{\mathbf{a}}_j-\Delta\tilde{\mathbf{a}}_{j-1}$. For $r\in\{1,2\}$, define the normalized temporal variation $\mathcal{V}_r(\tilde{\mathbf{a}})=\frac{1}{T-r}\sum_{j=r+1}^{T}\|\Delta^r\tilde{\mathbf{a}}_j\|_1$. The smoothness objective is
\begin{equation}
\mathcal{L}_{\mathrm{smooth}}
=\mathbb{E}\!\left[\sum_{r=1}^{2}\alpha_r\mathcal{V}_r(\tilde{\mathbf{a}})\right].
\label{eq:lsmooth}
\end{equation}
The $L_1$ norm is taken jointly over signed acceleration and steering. The first-order term penalizes abrupt command changes, while the second-order term penalizes rapid changes in command increments.

\textbf{Gear-transition consistency.}
The implementation regularizes the probability of the reverse-gear class rather than the full two-class probability vector. Let
$p_{\tau,j}^{\mathrm{rev}}=\mathrm{softmax}(\hat{\mathbf{g}}_{\tau,j})_1$. We define
\begin{equation}
\mathcal{L}_{\mathrm{flip}}
=
\mathbb{E}
\left[
\frac{1}{T-1}\sum_{j=2}^{T}
\left|p_{\tau,j}^{\mathrm{rev}}-p_{\tau,j-1}^{\mathrm{rev}}\right|
\right].
\label{eq:lflip}
\end{equation}
This term penalizes changes in reverse-gear probabilities across adjacent prediction steps, while Eq.~\eqref{eq:gear_loss} supervises the gear labels.

\textbf{Overall training objective.}
Let $\mathcal{L}_{\mathrm{gen}}=\mathcal{L}_{\mathrm{RF}}+\lambda_{\mathrm{gear}}\mathcal{L}_{\mathrm{gear}}$, $\mathcal{L}_{\mathrm{stab}}=\lambda_{\mathrm{smooth}}\mathcal{L}_{\mathrm{smooth}}+\lambda_{\mathrm{flip}}\mathcal{L}_{\mathrm{flip}}$, and $\mathcal{L}_{\mathrm{aux}}=\mathcal{L}_{\mathrm{depth}}+\mathcal{L}_{\mathrm{seg}}$, where $\mathcal{L}_{\mathrm{seg}}$ denotes the auxiliary BEV segmentation loss. The final objective is
\begin{equation}
\mathcal{L}=\mathcal{L}_{\mathrm{gen}}+\mathcal{L}_{\mathrm{stab}}+\lambda_{\mathrm{aux}}\mathcal{L}_{\mathrm{aux}}.
\label{eq:final_obj}
\end{equation}
The auxiliary perception branches are used only during training and discarded at inference.

\begin{table*}[t]
\centering
{\small
\setlength{\tabcolsep}{1mm}
\begin{tabular*}{\textwidth}{@{\extracolsep{\fill}}
    l
    cccccccc
    >{\columncolor{gray!15}}c@{}
}
\toprule
Method
& NTSR $\downarrow$
& CR $\downarrow$
& TR $\downarrow$
& OR $\downarrow$
& APE $\downarrow$
& AOE $\downarrow$
& APT $\downarrow$
& AIT $\downarrow$
& TSR $\uparrow$ \\
\midrule

TransFuser~\cite{chitta2022transfuser}
& 2.08
& 9.38
& 3.13
& \textbf{0.00}
& 0.250
& 1.059
& 14.346
& 0.118
& 85.42 \\

E2E Parking~\cite{yang2024e2e}
& 1.04
& 7.29
& 4.17
& 1.04
& 0.190
& 1.008
& 14.172
& \textbf{0.088}
& 86.46 \\

ParkFormer~\cite{fu2025parkformer}
& 2.08
& 3.13
& 5.21
& \textbf{0.00}
& 0.196
& 1.340
& 13.329
& 0.089
& 89.58 \\

DDPM-100
& 3.47
& 2.08
& 1.74
& 0.35
& \textbf{0.171}
& 1.002
& 15.029
& 0.300
& 92.36 \\

DDIM-20
& 2.08
& 7.29
& 4.17
& \textbf{0.00}
& 0.253
& 1.047
& 14.276
& 0.121
& 86.46 \\

Rectified Flow
& 3.13
& 3.13
& \textbf{1.04}
& \textbf{0.00}
& 0.219
& 1.016
& 15.010
& 0.103
& 92.71 \\

\textbf{ParkFlow}
& \textbf{0.35}
& \textbf{0.35}
& 1.74
& 0.69
& 0.231
& \textbf{0.864}
& \textbf{13.278}
& 0.093
& \textbf{96.88} \\

\bottomrule
\end{tabular*}}
\caption{Closed-loop evaluation results of different parking methods.
Outcome rates are percentages.
Higher TSR is better, while lower values are better for all other metrics.}
\label{tab:closed_loop_comparison}
\end{table*}

\begin{table*}[t]
\centering
{\small
\setlength{\tabcolsep}{1mm}
\begin{tabular*}{\textwidth}{@{\extracolsep{\fill}}
    lcc
    |ccccc
    |cccc>{\columncolor{gray!15}}c@{}
}
\toprule
\multirow{2}{*}{Variant}
& \multirow{2}{*}{$\mathcal{L}_{\mathrm{smooth}}$}
& \multirow{2}{*}{$\mathcal{L}_{\mathrm{flip}}$}
& \multicolumn{5}{c|}{Motion-quality Metrics}
& \multicolumn{5}{c}{Closed-loop Metrics} \\
\cmidrule(lr){4-8}
\cmidrule(lr){9-13}

&
&
& $S_{1}^{\mathrm{acc}} \downarrow$
& $S_{1}^{\mathrm{steer}} \downarrow$
& $S_{2}^{\mathrm{acc}} \downarrow$
& $S_{2}^{\mathrm{steer}} \downarrow$
& Gear Flip $\downarrow$
& NTSR $\downarrow$
& CR $\downarrow$
& TR $\downarrow$
& APE $\downarrow$
& TSR $\uparrow$ \\
\midrule

Base RF
&
&
& 0.1083
& 0.0539
& 0.1932
& 0.0924
& 4.67
& 3.13
& 3.13
& \textbf{1.04}
& 0.219
& 92.71 \\

RF + Smooth
& \checkmark
&
& \textbf{0.0799}
& 0.0269
& 0.1446
& \textbf{0.0454}
& 4.86
& 1.74
& 1.39
& 3.13
& \textbf{0.20}
& 93.75 \\

RF + Flip
&
& \checkmark
& 0.0988
& 0.0523
& 0.1708
& 0.0897
& \textbf{1.68}
& 1.04
& 1.04
& 2.43
& 0.24
& 95.49 \\

ParkFlow
& \checkmark
& \checkmark
& 0.0813
& \textbf{0.0268}
& \textbf{0.1426}
& 0.0455
& 1.73
& \textbf{0.35}
& \textbf{0.35}
& 1.74
& 0.231
& \textbf{96.88} \\

\bottomrule
\end{tabular*}}
\caption{Ablation study of the smoothness and gear-flip objectives.
TSR, NTSR, CR, and TR are reported as percentages.
Higher TSR is better, while lower values are better for all other metrics.}
\label{tab:objective_ablation}
\end{table*}

\section{Experiments}

\subsection{Experimental Setup}

\textbf{Dataset.}
Experiments are conducted on a self-collected autonomous parking dataset in
CARLA\@. The parking-lot layout is adapted from the scenario design of the E2E
Parking Dataset~\cite{gao2025e2e} to facilitate controlled comparison with
existing end-to-end parking methods. 

The simulated parking lot contains 64 parking spaces
(4 rows $\times$ 16 spaces), where target spaces are marked with a
red ``T'' and the remaining spaces are populated with randomly placed
static vehicles to create diverse parking scenarios.
To evaluate spatial generalization, we adopt a spatial isolation
strategy: even-numbered spaces are used for training, while odd-numbered
spaces are reserved for closed-loop testing.

Expert demonstrations are collected using an Xbox controller at 10 Hz.
Each demonstration contains multimodal observations, including four
surround-view RGB images, vehicle states, and target points, together
with control labels of acceleration, steering, and gear commands.

\textbf{Implementation Details.}
ParkFlow adopts conditional flow matching with a straight-line
probability path for control generation.
A Transformer decoder with eight layers predicts a time-conditioned
velocity field for four-step future control sequences and binary gear
states, conditioned on fused BEV features, ego-motion states, and
parking-goal representations.
The Rectified Flow velocity field is trained with the element-wise Smooth L1 objective in Eq.~\eqref{eq:rf_objective}, using $\beta=1$ and mean reduction. Continuous-action smoothness is evaluated on the single-forward-pass terminal-action estimate in Eq.~\eqref{eq:terminal_action_estimate}; the ODE solver is not unrolled during training. We use $\alpha_1=\alpha_2=1$, $\lambda_{\mathrm{gear}}=1.0$, $\lambda_{\mathrm{smooth}}=0.1$, and $\lambda_{\mathrm{flip}}=0.1$. The auxiliary BEV segmentation and depth-estimation losses are retained as training-only perception regularizers.

During inference, ParkFlow generates future control sequences using a
fixed-step Euler ODE solver with 20 integration steps. Gear logits are taken
from the final vector-field evaluation, without an additional decoder call,
so the default configuration uses 20 NFE. CARLA runs synchronously at 30\,Hz
(one simulation tick every $1/30$\,s). The policy replans at 10\,Hz and
predicts four commands spaced 0.1\,s apart. At each update, it applies the
first predicted acceleration, steering, and gear command and holds it constant
for three simulation ticks. It then replans using the latest observation.

The model is trained for 155 epochs using the Adam optimizer with an
initial learning rate of \(1.5\times10^{-4}\), a weight decay of
\(10^{-4}\), and coefficients
\(\beta_1=0.9\) and \(\beta_2=0.999\).
We employ cosine annealing learning-rate scheduling and BF16
mixed-precision training.

\textbf{Metrics.}
We evaluate the generated parking trajectories using both task-level
and motion-quality metrics.
Task completion is measured by Target Success Rate
(TSR), Non-Target Success Rate (NTSR), Collision Rate (CR), Timeout Rate (TR), and Outbound Rate (OR). 
To evaluate terminal accuracy and execution efficiency, we report
Average Position Error (APE), Average Orientation Error (AOE),
Average Parking Time (APT), and Average Inference Time (AIT).
For stabilization analysis, we additionally report first- and second-order
temporal variation metrics ($S_1$ and $S_2$) for acceleration and steering,
together with Gear Flip, the mean number of executed forward/reverse transitions per target-success episode.

\subsection{Closed-loop Evaluation}

Table~\ref{tab:closed_loop_comparison} compares ParkFlow with representative
end-to-end parking policies and generative control baselines under the reported
closed-loop CARLA protocol. We discuss the results from three complementary
perspectives: task completion, safety, and execution efficiency.

\textbf{Task completion and safety.}
ParkFlow achieves the highest TSR of 96.88\%, as reported in
Table~\ref{tab:closed_loop_comparison}. This corresponds to an absolute
improvement of 4.17 percentage points over the vanilla Rectified Flow
baseline (92.71\%) and 4.52 percentage points over DDPM-100 (92.36\%). The gain
is accompanied by a substantial reduction in failure outcomes: compared with
Rectified Flow, ParkFlow reduces both NTSR and CR from 3.13\% to 0.35\%.
Compared with E2E Parking, ParkFlow improves TSR by 10.42 percentage points and
reduces CR from 7.29\% to 0.35\%. These results indicate that the improvement is
not obtained by merely trading collisions for a higher completion rate.

\textbf{Accuracy and efficiency.}
ParkFlow attains the lowest AOE (0.864) and APT (13.278) among the evaluated
methods, while requiring 0.093\,s per planning call. Its AIT is close to the
fastest deterministic baselines (0.088--0.089\,s) and is substantially lower
than DDPM-100 (0.300\,s). ParkFlow does not achieve the lowest APE: its value of
0.231\,m is higher than those of DDPM-100 and Rectified Flow. This reflects a
closed-loop trade-off between minimizing point-wise terminal error and producing
controls that complete the maneuver safely and consistently. Overall, the
results support ParkFlow's favorable success--safety--efficiency balance rather
than uniform dominance on every individual metric.

\subsection{Stabilization Objective Ablation}

We isolate the effects of continuous-action smoothness and discrete
gear-transition consistency in Table~\ref{tab:objective_ablation}. All variants
share the same Rectified Flow architecture and closed-loop evaluation protocol;
only the stabilization terms are changed.

\textbf{Effect of continuous-action smoothness.}
Relative to Base RF, RF + Smooth reduces first-order variation in acceleration
and steering by 26.2\% and 50.1\%, respectively. The corresponding reductions
in second-order variation are 25.2\% and 50.9\%. APE decreases from
0.219\,m to 0.20\,m, and CR falls from 3.13\% to 1.39\%.

\textbf{Effect of gear-transition consistency.}
RF + Flip reduces the mean number of gear changes per successful episode
from 4.67 to 1.68, a 64.0\% reduction relative to Base RF.
NTSR and CR each decrease from 3.13\% to 1.04\%.
Fewer gear transitions do not necessarily imply fewer erroneous transitions.

\textbf{Complementarity of the two objectives.}
Combining both objectives yields the best overall closed-loop performance, with ParkFlow achieving 96.88 \% TSR and reducing both NTSR and CR to 0.35 \%. It also retains continuous-control regularity close to the smoothness-only variant and a gear-transition count close to the flip-only variant. Although it is not optimal on every secondary metric, the joint model provides the strongest overall balance across task success, safety, and control stability, supporting the joint optimization of the two stabilization objectives.

\subsection{Sampling Strategy and Integration-step Analysis}

\begin{table}[t]
\centering
{\small
\setlength{\tabcolsep}{1mm}
\begin{tabular*}{\columnwidth}{@{\extracolsep{\fill}}lrrrrr>{\columncolor{gray!15}}r@{}}
\toprule
Model & NFE &
CR $\downarrow$ &
TR $\downarrow$ &
APE $\downarrow$ &
Time (s) $\downarrow$ &
TSR $\uparrow$ \\
\midrule
DDPM & 20  & 3.13  & 22.92 & 0.3021 & 0.0934 & 61.46 \\
DDPM & 50  & 10.42 & 6.25  & 0.2002 & 0.2042 & 82.29 \\
DDPM & 100 & 2.08  & 1.74  & \textbf{0.1714} & 0.3000 & 92.36 \\
\midrule
DDIM & 10 & 11.46 & 6.25 & 0.2112 & 0.0943 & 80.21 \\
DDIM & 20 & 7.29  & 4.17 & 0.2531 & 0.1214 & 86.46 \\
\midrule
ParkFlow & 5  & 6.94 & 5.56 & 0.2800 & \textbf{0.0650} & 81.60 \\
ParkFlow & 10 & 4.51 & 1.74 & 0.2530 & 0.0720 & 88.89 \\
ParkFlow & 20 & \textbf{0.35} & 1.74 & 0.2310 & 0.0930 & \textbf{96.88} \\
ParkFlow & 25 & 1.04 & \textbf{1.04} & 0.2100 & 0.1020 & 95.83 \\
\bottomrule
\end{tabular*}}
\caption{Comparison of generative sampling strategies and inference budgets.
DDPM uses ancestral sampling, DDIM uses deterministic sampling, and ParkFlow uses Euler integration.
NFE denotes the number of network function evaluations. Rate-based metrics are
reported in percentage points.}
\label{tab:sampling_comparison}
\end{table}

Table~\ref{tab:sampling_comparison} evaluates how the generative formulation
and inference budget affect closed-loop behavior. The comparison reveals that
increasing the number of sampling or integration steps is beneficial up to a
moderate budget, but the improvement is not monotonic across all metrics.

\textbf{Diffusion sampling.}
DDPM improves markedly as the denoising budget grows: TSR increases from
61.46\% at 20 steps to 92.36\% at 100 steps. Inference time per call rises from
0.0934\,s to 0.3000\,s, a factor of 3.21, and the
intermediate 50-step configuration exhibits a high CR of 10.42\%. DDIM reduces
the number of evaluations, but its 20-step configuration reaches only 86.46\%
TSR with a CR of 7.29\%. These results illustrate that a larger or deterministic
diffusion budget does not by itself guarantee reliable closed-loop parking.

\textbf{Flow integration budget.}
For ParkFlow, increasing the Euler budget from 5 to 20 steps consistently
improves TSR (81.60\%$\rightarrow$96.88\%) and reduces CR
(6.94\%$\rightarrow$0.35\%), while inference time increases by only 0.028\,s.
Increasing the budget further to 25 steps improves APE and TR but slightly
reduces TSR to 95.83\% and increases CR to 1.04\%. Thus, more accurate numerical
integration does not translate monotonically into better closed-loop outcomes,
because the executed policy is also affected by receding-horizon feedback and
the learned vector field. We therefore select 20 Euler steps as the default
configuration because it provides the best observed success--safety trade-off.
At this setting, ParkFlow takes 0.0930\,s per planning call compared with
0.3000\,s for DDPM-100, and its TSR is 4.52 percentage points higher, although DDPM-100 retains a lower
APE\@. This comparison again highlights the distinction between point-wise
accuracy and reliable closed-loop task completion.

\section{Conclusion}

We presented ParkFlow, a stabilization-aware Rectified Flow policy for
end-to-end autonomous parking. ParkFlow incorporates continuous-action
smoothness and gear-transition consistency into the training objective while
retaining fixed-step ODE inference. In CARLA, the evaluated configuration
achieves 96.88\% TSR, 0.35\% CR, and 0.093\,s per planning call, and the
ablations show complementary effects of the two regularizers on continuous and
discrete control stability. The reported results do not directly compare
training-time regularization with separately tuned post-hoc filters; future work
will evaluate such baselines and validate the approach across more diverse
parking layouts and real-world conditions.

\section*{Acknowledgments}
This work was supported by the Anhui Provincial Science and Technology
Innovation Breakthrough Program (Project No.~202523f12050010).

\clearpage
\bibliography{references}

\end{document}